\documentclass{article}
\usepackage[preprint]{neurips_2026}
\usepackage[utf8]{inputenc}
\usepackage[T1]{fontenc}
\usepackage{hyperref}
\usepackage{url}
\usepackage{booktabs}
\usepackage{amsfonts}
\usepackage{amsmath}
\usepackage{amssymb}
\usepackage{nicefrac}
\usepackage{microtype}
\usepackage{xcolor}
\usepackage{graphicx}
\usepackage{float}
\usepackage{subcaption}
\usepackage{multirow}
\graphicspath{{figure_candidates/final/}}

\title{Metric Shift: Predicting Expensive Scientific Measurements from Cheap Ones}
\author{%
  Yangze Liu \\
  Shandong University \\
  \texttt{yangze2@illinois.edu} \\
  \And
  Zhongyi Han\thanks{Corresponding author.} \\
  Shandong University \\
  \texttt{zhongyi.han@sdu.edu.cn}
}

\begin{document}
\maketitle

\begin{abstract}
In scientific discovery, a single entity is often characterized by multiple related metrics. These metrics differ sharply in measurement burden: monetary cost, specialized instrumentation, technical expertise, or experimental turnaround. The cheap source metric is abundantly measured on every entity, while the expensive target metric is observed only on a small subset. For example, in drug discovery, high-throughput screening supplies a cheap activity metric on a large compound library, while IC$_{50}$ characterization is run on only a small subset. A model trained only on the abundant source metric predicts the target metric poorly, since the two are related but not equivalent. Practitioners therefore want to use the small set of target-metric labels together with the always-available source metric to predict the target on new entities. Yet this setting has no standardized machine-learning formulation and no cross-field benchmark, so each scientific community reinvents its own ad-hoc remedies. We name this regime \textbf{Metric Shift} and build the first cross-field benchmark for it. The benchmark contains 134 ordered metric pairs across six scientific fields and over 730K samples, with a uniform pair-validity filter and a fixed evaluation protocol. On this benchmark we evaluate ten methods, spanning simple baselines, auxiliary-signal methods that exploit the unlabeled source pool, classical regressors, and a reference baseline. We report three findings. \textbf{(i)} Plain concatenation of the source metric is a surprisingly strong baseline, stable across MLP, XGBoost, and GPR estimators, and generic auxiliary-signal methods fail to reliably beat it across the benchmark. \textbf{(ii)} The single systematic exception, where pretraining on the source metric helps on one dataset, suggests a candidate condition we call \emph{shared-substrate Metric Shift}. Two preregistered external tests did not confirm it, so we state shared substrate as a necessary but not sufficient condition for source pretraining to help. \textbf{(iii)} A reference baseline assembled from known components narrows the gap between concatenation and a fully supervised oracle, yet substantial headroom remains. This shows that the Metric Shift problem itself is tractable while leaving a concrete target for future methods.
\end{abstract}

\section{Introduction}
\label{sec:intro}

In scientific discovery, a single entity is routinely characterized by multiple related metrics, but at sharply asymmetric measurement burden. This burden can take many forms: monetary cost, specialized instrumentation, technical expertise, or experimental turnaround. The cheap source metric is collected at scale, while the expensive target metric is observed only on a small subset. This pattern recurs across fields. In drug discovery, high-throughput screening supplies a cheap activity metric that precedes a costlier IC$_{50}$ assay. In protein engineering, a deep mutational scan supplies a cheap fitness metric on thousands of variants, while a follow-up assay condition is run on only a few. In materials design, tabulated DFT properties such as formation energy and band gap are cheap, while elastic moduli require a separate, costlier calculation and Seebeck coefficients are available for fewer materials. In environmental monitoring, routine sensor channels are abundant, while specialized pollutant channels are deployed only at a subset of sites. We denote the cheap, abundant signal as the \textbf{source metric} $y_1$ and the expensive, sparse signal as the \textbf{target metric} $y_2$. Despite the prevalence of this pattern, machine learning has neither a unified formulation nor a cross-field benchmark for it, leaving each community to reinvent ad-hoc remedies.

\begin{figure}[t]
\centering
\includegraphics[width=\textwidth]{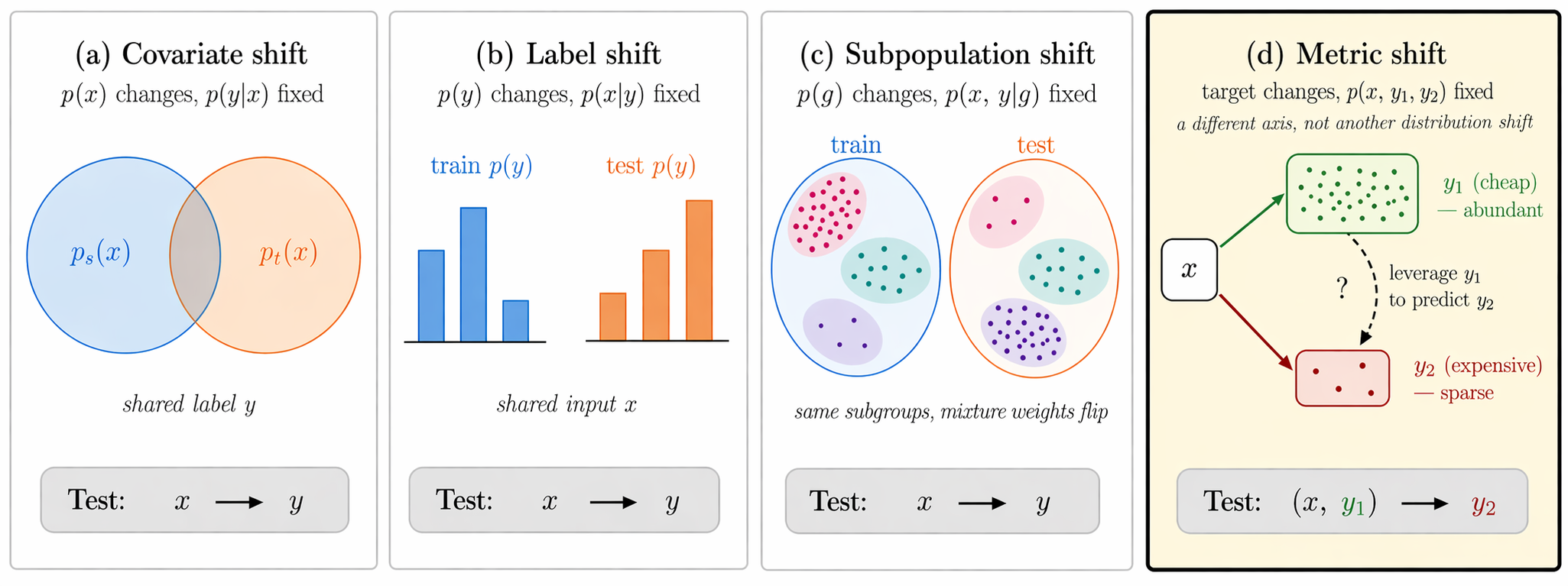}
\caption{Metric Shift contrasted with three classical distribution-shift regimes.}
\label{fig:shift_taxonomy}
\end{figure}

A natural first attempt is to train a model on the abundant source-metric labels and apply it directly to predict the target metric. This fails. Source and target are related but not equivalent, so a model fit to source labels does not transfer cleanly. The opposite extreme, training only on the few available target labels and ignoring the abundant source pool, throws away signal that is already on hand. The practical task therefore involves both signals: predict $y_2$ from the entity descriptors $x$ and the always-available source metric $y_1$, given a small labeled set of $(x, y_1, y_2)$ and an abundant unlabeled pool of $(x, y_1)$. We call this regime \textbf{Metric Shift}. Unlike covariate, label, or subpopulation shift, which keep the prediction task fixed and perturb the data distribution, Metric Shift keeps $p(x)$ fixed and switches the prediction target itself, with $y_1$ promoted from label to test-time conditioning input (Figure~\ref{fig:shift_taxonomy}, \S\ref{sec:related}). The central challenge is to exploit the source signal in $y_1$ without committing to a uniform coupling assumption between two related but non-equivalent metrics, since the $y_1, y_2$ relationship varies sharply across pairs (Spearman $|\rho|$ from near zero to 0.94 in our benchmark).

To study Metric Shift empirically, we build the first cross-field benchmark\footnote{Dataset: \url{https://huggingface.co/datasets/metric-shift/metric-shift-benchmark}.}: 134 ordered metric pairs across six scientific fields, totaling over 730K samples, under a uniform pair-validity filter (\S\ref{sec:benchmark}). On this benchmark we evaluate ten methods in four families: simple baselines (target-only and concat), auxiliary-signal methods that exploit the unlabeled $(x, y_1)$ pool, classical non-neural regressors (XGBoost and GPR), and a reference baseline based on iterative residual pseudo-labeling (IRPL). The release ships Croissant metadata and one-command reproduction. Three empirical findings emerge.
\begin{enumerate}
\item \textbf{Strong concat baseline.} Generic auxiliary-signal methods (semi-supervised and multi-task) fail to reliably beat plain concatenation of $y_1$ on this benchmark.
\item \textbf{Structural finding.} Pretraining on $y_1$ then transferring helps on a single dataset, suggesting a candidate sub-class we call \emph{shared-substrate Metric Shift} that we develop as a constructional dataset criterion in \S\ref{sec:results}.
\item \textbf{Tractability with headroom.} A reference baseline assembled from known components narrows the gap between concatenation and a fully supervised oracle. Substantial headroom remains. This shows that the Metric Shift problem itself is tractable and leaves a concrete target for future methods.
\end{enumerate}

\textbf{Contributions.} \textbf{(1) Formalization.} We isolate Metric Shift from classical distribution-shift regimes by two structural features: $y_1$ is a test-time conditioning input rather than a quantity to predict, and the prediction target switches from $y_1$ to $y_2$ rather than $p(x)$ shifting under a fixed task. \textbf{(2) Benchmark.} We release the first cross-field Metric Shift benchmark: 134 metric pairs across six scientific fields, over 730K samples, with Croissant metadata, a uniform pair-validity filter, a fixed evaluation protocol, and one-command reproduction. \textbf{(3) Empirical characterization.} We evaluate ten methods spanning four families and report the three findings above, including the constructional shared-substrate sub-class criterion together with the two preregistered external tests it did not pass, and the IRPL-defined headroom to oracle.

The remainder of the paper is organized as follows. \S\ref{sec:problem} formalizes Metric Shift. \S\ref{sec:related} contrasts it with related technique families and adjacent benchmarks. \S\ref{sec:benchmark} describes the benchmark. \S\ref{sec:exp} details the experimental setup. \S\ref{sec:results} presents results and discussion.

\section{Problem Formulation}
\label{sec:problem}

Throughout this paper, we use ``metric'' to mean a measured scientific quantity, not an evaluation score. Figure~\ref{fig:shift_taxonomy} situates Metric Shift against the three classical shift regimes it is most often conflated with. The remainder of this section formalizes the setup.

Let $x \in \mathbb{R}^d$ denote descriptors of a shared entity. For an ordered metric pair, the \textbf{source metric} $y_1 \in \mathbb{R}$ is available for every entity considered by the learner, while the \textbf{target metric} $y_2 \in \mathbb{R}$ is observed only for a subset.

\begin{align*}
L &= \{(x_i, y_{1,i}, y_{2,i})\}_{i=1}^{N_L},\\
U &= \{(x_i, y_{1,i})\}_{i=1}^{N_U}.
\end{align*}

\begin{itemize}
\item \textbf{Labeled set}: training entities where both metrics are available.
\item \textbf{Unlabeled pool}: training entities where $y_1$ is available but $y_2$ is not yet measured.
\end{itemize}

\textbf{Task}: learn $f(x, y_1) \to \hat{y}_2$ using $L$ (and optionally $U$). At test time, a new entity arrives with observed $(x, y_1)$ but unmeasured $y_2$, and the learner predicts $\hat{y}_2$ before $y_2$ is measured.

This definition is separate from any particular solver. Although the predictor can be written as $f(x, y_1)$, Metric Shift is not defined by a model class. Concat, pseudo labeling, multi task learning, and domain adaptation tools are possible ways to solve the task. They are not the task itself. The task is defined by the observation pattern: $y_1$ is available for training and test entities, while $y_2$ is sparse during training and unmeasured at test time.

An ordered pair $(y_1, y_2)$ is a meaningful Metric Shift problem only when $y_1$ carries nontrivial but non-deterministic information about $y_2$ beyond $x$: a deterministic $y_1 \leftrightarrow y_2$ relationship makes the task trivial, while a conditionally uninformative $y_1$ reduces it to target-only regression on $L$. The specific pair-validity filter we apply to realize this principle (correlation threshold, exclusion of known functional relationships, within-entity construction for DMS assays) is a benchmark design choice stated in \S\ref{sec:benchmark}.

\section{Related Work}
\label{sec:related}

\textbf{Multi-fidelity regression} is the closest conceptual neighbor, but rests on a stronger structural assumption. Classical multi-fidelity methods, including co-kriging~\citep{kennedy_2000_cokriging}, autoregressive Gaussian-process hierarchies~\citep{legratiet_2014_recursive}, and multi-fidelity deep networks~\citep{perdikaris_2017_nonlinear,meng_2020_composite}, treat $y_1$ and $y_2$ as hierarchical approximations of a single underlying function and impose an explicit coupling prior (e.g., $y_2(x) = \rho(x) \cdot y_1(x) + \delta(x)$, with $\delta$ a Gaussian-process discrepancy). Metric Shift drops this assumption: $y_1$ and $y_2$ are distinct measured quantities on the same entity (activity assay vs IC$_{50}$, cheap DFT quantities vs transport or elastic properties, two different DMS assays), not hierarchical estimates of a shared function. Correspondingly the 134 pairs in our benchmark span Spearman $|\rho|$ from near zero to 0.94, a regime where no single coupling prior is uniformly appropriate, so our canonical baseline is plain concatenation, which imposes no explicit hierarchical coupling prior. Empirically we find no linear relationship between $|\rho|$ and per-pair IRPL gain (Pearson $\approx 0$, Appendix~\ref{app:pair_analysis}), further indicating that the information $y_1$ carries about $y_2$ is not captured by a single-axis correlation-strength statistic that coupling priors implicitly index. GPR appears as one of the classical regressors in family~(c) (Appendix~\ref{app:classical}), serving as the coupling-free classical representative of this lineage. A full co-kriging / MF-DNN evaluation would require a coupling prior well-specified across the entire $|\rho|$ range our benchmark spans, whereas Metric Shift deliberately includes pairs for which no single such prior is appropriate.

\textbf{Semi-supervised learning} has produced a rich set of mechanisms for exploiting unlabeled data, including pseudo-labeling, consistency regularization, multi-task sharing, graph-based label smoothing, and pretrain-then-adapt. Their best-known instantiations are in vision (FixMatch~\citep{sohn_2020_fixmatch}, FlexMatch~\citep{zhang_2021_flexmatch}, FreeMatch~\citep{wang_2023_freematch}, Mean Teacher~\citep{tarvainen_2017_meanteacher}), and rest on assumptions (discrete labels, label-preserving augmentations, a cluster assumption on pixel-space neighborhoods) that do not directly transfer to continuous $y_2$ on 5--22-dim scientific descriptors. We therefore retain the \emph{mechanisms} and discard the vision-specific instantiation, yielding five \textbf{auxiliary-signal} methods: MTL, Graph LP (graph label propagation), Pretrain+Gated, consistency regularization, and vanilla pseudo-label. Each uses the training-time $(x, y_1)$ pool through a different inductive bias rather than assuming a vision-style SSL recipe. The mapping from SSL primitives to our auxiliary-signal variants is in Appendix~\ref{app:vision_ssl}.

\textbf{Classical distribution-shift regimes}, namely covariate, label, and subpopulation shift (Figure~\ref{fig:shift_taxonomy}a--c), all keep the prediction task fixed and perturb how train and test distributions diverge, over $x$, $y$, or subgroup composition. Metric Shift is orthogonal: $p(x)$ is held fixed and the prediction \emph{target} changes from $y_1$ to $y_2$, with $y_1$ retained as a test-time conditioning input. Within this family, domain adaptation, e.g., DANN~\citep{ganin_2016_dann} and CORAL~\citep{sun_2016_coral}, is closest in tooling but is built to align feature distributions across domains, a problem that does not arise here. The challenge in Metric Shift is instead to exploit $y_1$ as a conditioning input under a $y_1$-$y_2$ relationship that varies sharply across pairs and admits no uniform coupling assumption.

\textbf{Adjacent benchmarks} lack at least one of the two defining axes: always-available cheap $y_1$ at test time, sparsely-labeled expensive $y_2$ on the same entity. WILDS~\citep{koh_2021_wilds} and DomainBed~\citep{gulrajani_2021_domainbed} vary $p(x)$ under a single target. TDC~\citep{huang_2021_tdc}, MoleculeNet~\citep{wu_2018_moleculenet}, and OGB~\citep{hu_2020_ogb} curate many tasks but treat co-occurring metrics (e.g.\ logP and solubility) as separate targets, never as cheap$\to$expensive pipelines. \citet{grinsztajn_2022_tabular}, OpenML-CC18~\citep{bischl_2021_openml}, and TabZilla~\citep{mcelfresh_2023_tabzilla} study iid tabular inductive bias. USB~\citep{wang_2022_usb} varies labeled ratio under one label type. YAHPO Gym~\citep{pfisterer_2022_yahpo} and HPOBench~\citep{eggensperger_2021_hpobench} are training-time compute fidelity, not test-time measurement cost. To our knowledge no existing benchmark instantiates this regime across scientific fields.

\section{The Metric Shift Benchmark}
\label{sec:benchmark}

Three principles guide our benchmark construction. First, \textbf{single source integrity}: each dataset comes from a single authoritative source. Second, \textbf{low dimensional features}: we use standard descriptors from each field, with between 5 and 22 dimensions, to make $y_1$'s contribution easier to isolate. Third, \textbf{field diversity}: we span six scientific fields to test whether findings generalize. The cheap-to-expensive measurement pipeline is the motivating scientific regime for Metric Shift. Some pair orderings reflect direct measurement-cost asymmetry (e.g., HTS $\to$ IC$_{50}$ in pharmacology); others reflect availability (e.g., Seebeck coefficients, available for fewer materials than tabulated DFT properties) or sensor-recalibration asymmetries that share the same observation pattern (one signal abundant, the other sparse). The benchmark task is defined by this observation pattern, not by any single physical notion of cost. For each ordered metric pair, the source metric is available as input at test time, while target metric labels are available only for a small subset of training entities. Table~\ref{tab:benchmark_stats} summarizes the resulting benchmark inventory.

\begin{table}[!ht]
\centering
\caption{Benchmark statistics.}
\label{tab:benchmark_stats}
\begingroup
\footnotesize
\setlength{\tabcolsep}{4pt}
\renewcommand{\arraystretch}{0.92}
\begin{tabular}{llrrrr}
\toprule
Dataset & Field & $n_\text{samples}$ & Feat.\ dim & $n_\text{metrics}$ & Valid pairs \\
\midrule
\texttt{zinc250k} & Drug chemistry & 249,455 & 14 & 3 & 6 \\
\texttt{air\_quality} & Environmental & 382,168 & 7 & 6 & 28 \\
\texttt{jarvis\_materials} & Materials science & 10,800 & 14 & 6 & 30 \\
\texttt{protein\_fitness\_expanded} & Protein biology & 61,704 & 22 & 24 & 38 \\
\texttt{drug\_admet} & Pharmacology & 1,523 & 14 & 4 & 12 \\
\texttt{climate\_stations} & Climate & 28,488 & 5 & 5 & 20 \\
\textbf{Total} & --- & \textbf{734{,}138} & --- & --- & \textbf{134} \\
\bottomrule
\end{tabular}
\endgroup
\end{table}

The six datasets span six scientific fields (drug chemistry, pharmacology, protein biology, materials science, environmental monitoring, and climate science) and are deliberately heterogeneous in scale (1.5K to 380K samples), in feature provenance (computed descriptors versus tabulated covariates), and in the nature of the source-to-target asymmetry. For each dataset we apply a uniform pair-validity filter, recorded in each \texttt{metadata.json}. (i) $|\mathrm{Spearman}(y_1, y_2)| < 0.95$ avoids trivially redundant tasks (e.g., thermodynamic energies differing by a constant). (ii) We exclude pairs with known functional relationships (e.g., PM$_{2.5}$ being a mass subcomponent of PM$_{10}$). (iii) We enforce within-entity pair construction for DMS assays (\texttt{protein\_fitness\_expanded}: pairs never cross proteins).

We summarize the six datasets below, emphasizing the source-to-target asymmetry that places each in the Metric Shift regime. Full feature columns, dedup rules, and curation choices are in Appendix~\ref{app:curation}. Licenses and attribution are in Appendix~\ref{app:licenses}. Feature-dimensionality headroom under higher-dim embeddings on \texttt{zinc250k} and \texttt{jarvis\_materials} is in Appendix~\ref{app:headroom}.

\textbf{\texttt{zinc250k}}~\citep{irwin_2005_zinc, sterling_2015_zinc15, gomez_bombarelli_2018_vae}: all three descriptors (logP, QED, and synthetic accessibility) are microsecond-scale RDKit computations on the same molecules, so this dataset carries no acquisition-cost asymmetry and serves as a deterministic-descriptor, large-$N$ control for the observation pattern itself.

\textbf{\texttt{air\_quality}}~\citep{zhang_2017_airquality, chen_2017_uci_airquality}: same-site, same-hour pollutant imputation when one sensor channel fails or recalibrates while routine meteorological covariates and the other pollutants remain available.

\textbf{\texttt{jarvis\_materials}}~\citep{choudhary_2020_jarvis}: tabulated DFT properties (formation energy, band gap) are computed for essentially every entry, Voigt elastic moduli require a separate and costlier finite-distortion calculation, and n/p-Seebeck coefficients come from BoltzTraP post-processing of the existing relaxation, so the sparser upstream Seebeck coverage reflects convergence failures on metals and small-gap materials rather than cost.

\textbf{\texttt{protein\_fitness\_expanded}}~\citep{notin_2023_proteingym}: within-protein DMS-assay pairs where $y_1$ and $y_2$ are distinct readouts on the same protein, matching the engineering bottleneck of following a large screen with a costlier assay condition. \textbf{Our benchmark's only shared-substrate dataset (\S\ref{sec:intro}), 38/134 pairs}.

\textbf{\texttt{drug\_admet}}~\citep{fang_2023_admet}: rat and human microsomal clearance are run in parallel under the same protocol and kinetic solubility belongs to the same Tier I assay panel, so the four readouts form two layers (three Tier I readouts and an MDR1-MDCK efflux assay measured on a partially overlapping compound subset) rather than a three-stage funnel.

\textbf{\texttt{climate\_stations}}~\citep{zippenfenig_2023_openmeteo, hersbach_2020_era5}: many stations measure temperature reliably but lack a precipitation gauge or pyranometer, so downstream applications must impute the missing variable from the rest.

Enumerating all ordered $(y_1, y_2)$ pairs and applying the validity filter yields 134 pairs across six datasets. The pairs span a wide range of Spearman correlations. The filter threshold is $|\rho| < 0.95$, and the observed range is $-0.81$ to $+0.94$. These pairs represent settings from near-uncorrelated metrics to highly but not trivially related ones. This diversity is intentional: it allows us to characterize under what conditions Metric Shift methods succeed.

\section{Experimental Setup}
\label{sec:exp}

Our six datasets are fully labeled at source. To instantiate the sparse-$y_2$ condition of \S\ref{sec:problem} per pair, we first create a 60/20/20 train/val/test split and then reveal only a fraction $r_L$ of training $y_2$ values as the labeled set $L$, treating the remaining training entities as $U$ (retaining $x$ and $y_1$). Validation and test entities are held out, not reused as unlabeled training data. The specific choice of $r_L$ is a benchmark-design knob we ablate, not part of the problem definition. Protocol: fixed $r_L = 20\%$ main setting (Figure~\ref{fig:ratio} ablates $r_L \in \{1\%, 5\%, 20\%\}$), 5 model seeds unless stated otherwise, split at \texttt{split\_seed=42}, and StandardScaler fit on labeled train only. Default neural model: 3-layer MLP (hidden 256), Adam lr=1e-3, batch 256, early stopping patience 10. Metrics and significance protocol are stated once at the end of this section. The release repository provides one-command reproduction via \texttt{bash reproduce.sh} (equivalently, \texttt{python -m metric\_shift.run\_all}), which regenerates every table and figure on a single commodity GPU. Raw per-seed per-pair CSVs are released with the code, enabling alternative FDR thresholds or pair-level re-slicing without rerunning experiments.

Split-seed sensitivity (three alternate seeds on three size-stratified datasets) is reported in Appendix~\ref{app:split_sensitivity}. Sign and per-pair ordering of concat's improvement are preserved across all four split seeds.

We use random 60/20/20 splits as the primary protocol. Structure-aware splits (e.g., scaffold split for molecules, protein-level split for DMS, composition-family split for crystals, station- or time-based splits for environmental and climate data) likely tighten the headroom-to-oracle gap by removing same-entity neighbors from the test set, and are an explicit benchmark extension we leave to follow-up work.

We group the ten evaluated methods as follows.

\textbf{(a) Simple baselines.}
\begin{itemize}
\item \textbf{Target-only}: $f(x) \to y_2$ on the labeled set, ignoring $y_1$. Used to measure $y_1$'s marginal contribution.
\item \textbf{Concatenation (Concat)}: $f([x, y_1]) \to y_2$ on the labeled set, treating $y_1$ as an ordinary feature. This is our primary point of comparison.
\end{itemize}

\textbf{(b) Auxiliary-signal methods on unlabeled $U = \{(x_i, y_{1,i})\}$.} Each uses the training-time $(x, y_1)$ pool through a different inductive bias:
\begin{itemize}
\item \textbf{MTL}: shared encoder predicts $y_1$ on all data, $y_2$ on labeled only.
\item \textbf{Graph LP}: KNN graph in $[x, y_1]$ space with iterative label propagation for pseudo-$y_2$.
\item \textbf{Pretrain+Gated}: pretrain $x \to y_1$ on $U$, then fine-tune for $y_2$ using a $y_1$-gated architecture where $y_1$ modulates the encoder hidden state via elementwise gating before the $y_2$ head.
\item \textbf{Consistency}: enforce prediction stability under perturbation of $[x, y_1]$.
\item \textbf{Vanilla Pseudo-label}: bootstrap ensemble, followed by retraining on a high-confidence pseudo-labeled subset.
\end{itemize}

\textbf{(c) Classical low-dim regressors (cross-check).} We add XGBoost (500 trees, depth 6, learning rate 0.05, early stopping after 20 rounds), GPR (exact on datasets $\leq$10K, sparse variational GP otherwise), and FT-Transformer~\citep{gorishniy_2021_ftt} as non-MLP sanity checks. At $r_L = 20\%$ all four estimator classes reproduce the concat-helps-everywhere pattern on all six datasets (Appendix~\ref{app:classical}).

\textbf{(d) IRPL reference baseline.} Unlabeled samples are added in three curriculum rounds (20\% $\to$ 35\% $\to$ 50\%, ranked by bootstrap-variance confidence). After each round, a small correction MLP is fit on labeled-train residuals and applied to the next round's pseudo-labels to prevent drift. The round with best validation $R^2$ is kept.

We report $R^2$ and Spearman $\rho$ on each pair, because ranking and absolute accuracy can disagree. Significance: paired two-sided $t$-test across model seeds per pair, then BH-FDR at $q = 0.05$ applied separately within each method/baseline comparison. Concat vs.\ target-only, vanilla pseudo-label, and IRPL use 5 seeds. MTL, Graph LP, and Consistency use 3 seeds, and Pretrain+Gated uses 10. Aggregation is \textbf{macro-median} (per-dataset median, then median across datasets) so 38-pair datasets do not dominate 6-pair ones. Tables report both raw $p < 0.05$ and FDR $q < 0.05$ counts. Per-pair numbers and adjusted $p$-values are released.

\section{Results and Discussion}
\label{sec:results}

We organize our results around three questions. First, does the source metric available at test time provide stable information for predicting $y_2$? Second, can methods that use the unlabeled $(x, y_1)$ pool reliably beat concat? Third, how does method quality vary with labeled budget, and what predicts transferability across pairs? Table~\ref{tab:main} separates two comparisons: concat against target-only, and pseudo-label or IRPL against concat.

\begin{table}[!ht]
\centering
\caption{Main benchmark results at $r_L = 20\%$ over 5 seeds. All $\Delta R^2$ values are relative (\%). The final column reports IRPL gain over concat / gap to the $100\%$-labeled concat oracle.}
\label{tab:main}
\resizebox{\textwidth}{!}{%
\begin{tabular}{lr|rr|rrr}
\toprule
 & & \multicolumn{2}{c|}{Value of $y_1$ (concat vs.\ target-only)} & \multicolumn{3}{c}{Beyond concat (vs.\ concat)} \\
Dataset & Pairs & $R^2$ sig (raw/FDR) & Median $\Delta R^2$ & PL sig (raw/FDR) & IRPL sig (raw/FDR) & IRPL $\Delta R^2$ / Gap to oracle \\
\midrule
\texttt{zinc250k} & 6 & 6/6 & $+4.9\%$ & 6/6 & 6/6 & $+1.60\%$ / $3.3\%$ \\
\texttt{air\_quality} & 28 & 28/28 & $+54.2\%$ & 22/12 & 28/28 & $+0.94\%$ / $3.8\%$ \\
\texttt{jarvis\_materials} & 30 & 19/19 & $+3.2\%$ & 25/20 & 25/24 & $+2.50\%$ / $7.1\%$ \\
\texttt{protein\_fitness\_expanded} & 38 & 36/36 & $+434\%$ & 7/3 & 10/4 & $+2.28\%$ / $10.5\%$ \\
\texttt{drug\_admet} & 12 & 6/6 & $+22.1\%$ & 0/0 & 2/0 & $-0.08\%$ / $17.9\%$ \\
\texttt{climate\_stations} & 20 & 17/17 & $+5.9\%$ & 2/1 & 12/9 & $+0.33\%$ / $1.6\%$ \\
\textbf{Macro-median} & \textbf{134} & \textbf{112/112 of 134} & {\boldmath\bfseries $+14.0\%$} & \textbf{62/42 of 134} & \textbf{83/71 of 134} & {\boldmath\bfseries $+1.27\%$} / \textbf{5.4\%} \\
\bottomrule
\end{tabular}%
}
\end{table}

\noindent
\begin{minipage}[t]{0.50\textwidth}
\vspace{0pt}
Concat beats target-only on all six datasets. The magnitude spans $+3.2\%$ (\texttt{jarvis\_materials}) to $+434\%$ (\texttt{protein\_fitness\_expanded}, where $x$-only is near chance). Figure~\ref{fig:per-pair-scatter} shows the pair-level pattern. Concat gains are robust to FDR: 112/134 raw wins survive BH-FDR with zero attrition, and Spearman gains are broader still (114/134 pairs improve, including 30/30 on \texttt{jarvis\_materials} where some $R^2$ pairs lose FDR). For methods beyond concat, IRPL beats concat on 83/134 pairs raw and \textbf{71/134 under BH-FDR} (14\% attrition) vs.\ vanilla pseudo-label's 62 $\to$ 42 (32\% attrition). The weak spot for IRPL at $r_L = 20\%$ is \texttt{drug\_admet}, where its 2/12 raw wins do not survive BH-FDR. The labeled-ratio ablation (Figure~\ref{fig:ratio}) shows this pattern reverses as $r_L$ shrinks.
\end{minipage}\hfill
\begin{minipage}[t]{0.48\textwidth}
\vspace{0pt}
\centering
\includegraphics[width=0.92\linewidth]{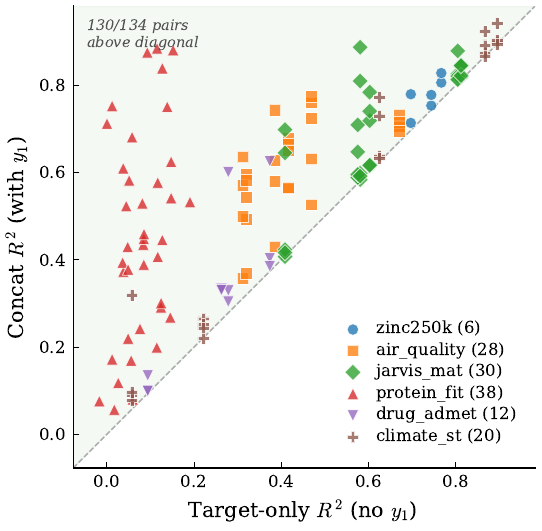}
\captionof{figure}{Per-pair concat $R^2$ vs.\ target-only $R^2$ across all 134 pairs, colored by dataset. Dashed line: $y=x$.}
\label{fig:per-pair-scatter}
\end{minipage}
\vspace{0.5em}

\noindent
\begin{minipage}[t]{0.50\textwidth}
\vspace{0pt}
Figure~\ref{fig:method_comparison} summarizes gains over concat. Three of the four remaining auxiliary-signal methods systematically fail: MTL 1/134 raw (1 FDR), overall median $\Delta R^2 = -0.045$ (catastrophic on \texttt{protein\_fitness\_expanded}, where the per-dataset median is $-0.317$). Graph LP has 8/134 raw wins and 2/134 FDR wins. Consistency has 5/134 raw wins and no FDR wins. A 29-configuration hyperparameter grid on held-out pairs from \texttt{zinc250k} and \texttt{drug\_admet} shows no configuration beats concat on any held-out pair (Appendix~\ref{app:sensitivity}), so the failure is stable under tuning. \textbf{Pretrain+Gated is an informative exception}: over 10 seeds, 17/38 BH-FDR wins and 6 significant losses on \texttt{protein\_fitness\_expanded} against 7 wins and 81 significant losses on the other 96 pairs, a per-dataset separation we explain below.
\end{minipage}\hfill
\begin{minipage}[t]{0.48\textwidth}
\vspace{0pt}
\centering
\includegraphics[width=\linewidth]{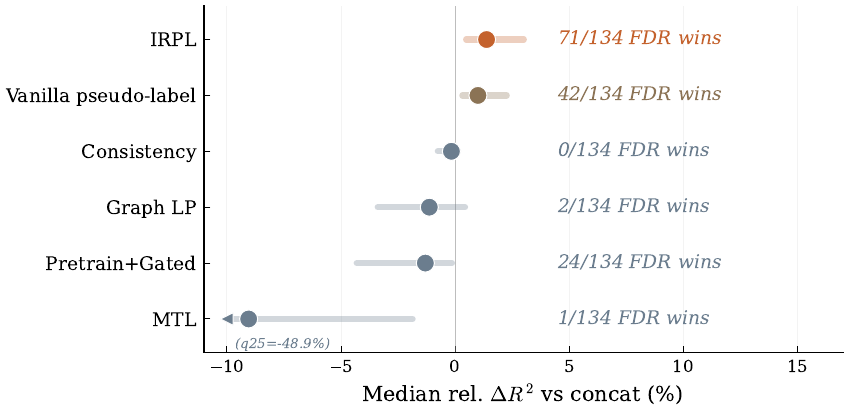}
\captionof{figure}{Per-method gains over concat across all 134 pairs. Bars show interquartile range. Right labels report BH-FDR significant wins at $q = 0.05$.}
\label{fig:method_comparison}
\end{minipage}
\vspace{0.5em}

\noindent
\begin{minipage}[t]{0.50\textwidth}
\vspace{0pt}
Figure~\ref{fig:ratio} reveals a single interpretable pattern: \textbf{IRPL's advantage concentrates where the concat baseline is weakest, and grows as labeled data shrinks}. On the two datasets with the lowest 20\%-labeled concat baselines, namely \texttt{drug\_admet} ($R^2 \approx 0.33$) and \texttt{protein\_fitness\_expanded} ($R^2 \approx 0.44$), IRPL produces its largest gains, and those gains grow as $r_L$ decreases. Concretely, on \texttt{drug\_admet} IRPL moves from tied with concat at 20\% labeled (2/12 raw wins, 0 after BH-FDR, median $\Delta R^2 \approx 0$) to 8/12 BH-FDR significant wins with median $\Delta R^2 = +0.082$ at 1\% labeled.
\end{minipage}\hfill
\begin{minipage}[t]{0.48\textwidth}
\vspace{0pt}
\centering
\includegraphics[width=\linewidth]{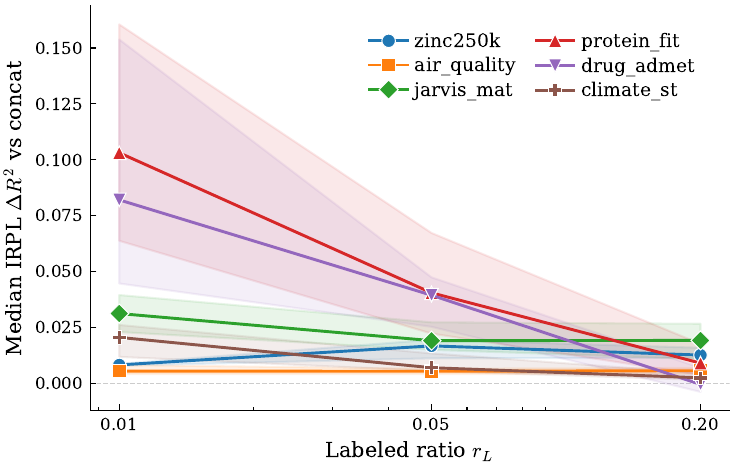}
\captionof{figure}{IRPL $\Delta R^2$ over concat baseline at $r_L \in \{1\%, 5\%, 20\%\}$, one line per dataset.}
\label{fig:ratio}
\end{minipage}
\vspace{0.5em}

On datasets where concat is already strong (\texttt{air\_quality}, \texttt{zinc250k}), IRPL provides small, consistent gains ($\Delta R^2 \in [+0.005, +0.017]$) regardless of $r_L$, useful as a safe default, not transformative. A vanilla pseudo-label baseline run under the same $r_L$ ablation shows the opposite pattern: macro-median $\Delta R^2$ is flat or slightly decreasing as $r_L$ shrinks ($+0.006 \to +0.003$), and BH-FDR wins collapse from 42/134 at $r_L = 20\%$ to $5/134$ at $r_L = 5\%$ and $0/134$ at $r_L = 1\%$. IRPL's low-$r_L$ strengthening is therefore attributable to the curriculum and residual-calibration components, not to pseudo-labeling alone (Appendix~\ref{app:vanilla_pl_ratio}).

The last column of Table~\ref{tab:main} quantifies the remaining headroom: at $r_L = 20\%$, IRPL is a macro-median $5.4\%$ (relative $R^2$) below concat trained on $100\%$ labeled $y_2$, with the largest gaps on the two lowest-concat-baseline datasets (\texttt{drug\_admet}, \texttt{protein\_fitness\_expanded}). This is the quantity we read as concrete benchmark headroom for future methods.

At the per-pair level, neither $|\mathrm{Spearman}(y_1, y_2)|$ nor baseline concat $R^2$ reliably predicts IRPL gains across the 134 pairs (Appendix~\ref{app:pair_analysis}). The dataset-level concentration pattern in Figure~\ref{fig:ratio} does not reduce to a simple pair-level predictor. We attribute this to dataset-level signal arising from high-order properties of the joint $(x, y_1, y_2)$ distribution that first-order summaries like marginal $|\rho|$ and baseline concat $R^2$ do not capture.

The concatenation baseline succeeds because $y_1$ carries \textbf{direct conditional information} about $y_2$. The model $f([x, y_1]) \to y_2$ can learn the conditional distribution $p(y_2 \mid x, y_1)$, which is more concentrated than $p(y_2 \mid x)$ alone. This holds regardless of the Spearman correlation magnitude: even weakly correlated $(y_1, y_2)$ pairs can have structured conditional dependencies that a nonlinear model exploits. The effect is amplified in low-dimensional feature spaces (5--22 dim), where $y_1$ represents a larger relative fraction of the total information.

The key negative result is not that any single method is weak, but that \textbf{the auxiliary-signal family fails to reliably beat concat benchmark-wide} under BH-FDR at $q = 0.05$. MTL: 1/134 raw/FDR wins, overall median $\Delta R^2 = -0.045$ (catastrophic on \texttt{protein\_fitness\_expanded}, where per-dataset median is $-0.317$). Graph LP: 8/134 raw, 2/134 FDR. Consistency: 5/134 raw, 0/134 FDR. Vanilla pseudo-label: 42/134 BH-FDR wins, the benchmark-wide best of the five but still fewer than one third of pairs. Pretrain+Gated is the structural exception discussed next: over 10 seeds, 17/38 BH-FDR wins and 6 significant losses on \texttt{protein\_fitness\_expanded}, against 7 wins and 81 significant losses on the other 96 pairs. Because tuning does not remove this pattern (Appendix~\ref{app:sensitivity}), we treat it as a benchmark-level \textbf{failure mode}.

This failure is also not an artifact of neural-network inductive bias. XGBoost, GPR, and FT-Transformer (\S\ref{sec:exp} family~(c), Appendix~\ref{app:classical}) reproduce the concat advantage on all six datasets at $r_L = 20\%$, retaining BH-FDR wins on at least half of the \texttt{jarvis\_materials} and \texttt{climate\_stations} pairs: 24/30 and 17/20 for XGBoost, 20/30 and 19/20 for GPR, and 15/30 and 18/20 for FT-Transformer (vs.\ 19/30 and 17/20 for the MLP). The concatenation advantage is stable across MLP, tree-ensemble, kernel regressor, and tabular-transformer families.

\textbf{One informative exception.} Over 10 seeds, Pretrain+Gated wins on 17/38 pairs of \texttt{protein\_fitness\_expanded} (45\% BH-FDR significant, median $\Delta = +0.009$) with 6 significant losses, against 7 wins and 81 significant losses on the 96 pairs of the other five datasets, each of which has a negative median $\Delta$. We treat this exception as a positive finding \emph{about the structure of that dataset}, not a general counterexample to the failure story: \texttt{protein\_fitness\_expanded} is the only dataset where $y_1$ and $y_2$ are different assays on a shared biological substrate.

\textbf{A constructional criterion for \emph{shared-substrate Metric Shift}.} We define this sub-class as ordered pairs where $y_1$ and $y_2$ are two different assay readouts of the same underlying entity and $y_1$ is not truncated by the selection process that produces the $y_2$ samples. Under this construction, an encoder trained to predict $y_1$ from $x$ receives direct supervision on entity-specific variation that $y_2$ also depends on, so finetuning onto $y_2$ can benefit even when the marginal $y_1 \leftrightarrow y_2$ correlation is not itself decisive. Shared substrate is a necessary but not sufficient condition for Pretrain+Gated to help (see the external tests below). This definition uses only dataset construction, not Pretrain+Gated $R^2$ numbers. It separates our six datasets by construction:

\begin{itemize}
\item \texttt{protein\_fitness\_expanded}: pairs are, by construction, distinct DMS assays on the same protein (10 proteins $\times$ 2--4 assay conditions per protein, pair construction never crosses proteins by design). An $x \to y_1$ encoder is trained on the same protein-specific mutational landscape that $y_2$ later queries. \textbf{Prediction: Pretrain+Gated should succeed.}
\item \texttt{zinc250k}, \texttt{drug\_admet}: pairs are different molecular properties (QED, logP, SAS, or different ADME endpoints) of the same molecule. RDKit descriptors already encode the molecule. No ``substrate representation'' is hidden inside $y_1$ that $x$ does not already expose. \textbf{Prediction: Pretrain+Gated should not beat concat.}
\item \texttt{jarvis\_materials}: pairs are different physical properties (formation energy, band gap, Seebeck, moduli) of the same crystal, but each property reflects a distinct physical regime (electronic vs.\ mechanical vs.\ thermoelectric) and there is no single ``crystal encoder'' a $y_1$-pretrain would sharpen. \textbf{Prediction: no.}
\item \texttt{air\_quality}: pairs are different pollutants measured at the same site-hour. $y_1$ and $y_2$ are physically distinct species, not different metrics of the same underlying entity. \textbf{Prediction: no.}
\item \texttt{climate\_stations}: pairs are different climate variables at the same location-day. The same argument applies. \textbf{Prediction: no.}
\end{itemize}

\textbf{What we observed.} Over 10 seeds, Pretrain+Gated produces 17/38 BH-FDR significant wins and 6 significant losses on \texttt{protein\_fitness\_expanded} (the one predicted hit) and 7 wins against 81 significant losses on the 96 pairs of the five datasets we predicted would not hit (Fisher exact $p = 1.9\times10^{-6}$). \texttt{protein\_fitness\_expanded} is the only dataset with a positive median $\Delta R^2$. This per-dataset separation holds within our benchmark. In two preregistered external tests on shared-substrate pair sets, Pretrain+Gated won on 1/94 MF-PCBA pairs~\citep{buterez_2023_mfpcba} and on 43/182 single-cell CITE-seq pairs~\citep{tenx_2018_pbmc_citeseq}, below the preregistered thresholds of 47/94 and 92/182. The criterion therefore describes our benchmark but does not predict beyond it. A future general-purpose Metric Shift method could benefit from detecting whether a pair satisfies the shared-substrate condition and routing accordingly. On our benchmark, such a meta-method would need to match Pretrain+Gated on \texttt{protein\_fitness\_expanded} while matching IRPL or better on the other five datasets.

Shared-substrate Metric Shift is not exhausted by DMS-on-same-protein. The criterion is purely constructional (two distinct metrics of the same underlying entity), so it makes falsifiable predictions on benchmarks we have not yet built. MF-PCBA and CITE-seq are two such pair sets, and Pretrain+Gated reached neither preregistered threshold. Where $y_1$ and $y_2$ are physically distinct properties of the same entity, we expect it not to reliably beat concat. Confirming or refuting such predictions on future data is a benchmark extension we invite.

\section{Conclusion}
\label{sec:conclusion}

Across the natural and life sciences, the same entity is routinely characterized by multiple related metrics whose measurement burdens differ by orders of magnitude in money, instrumentation, expertise, or turnaround time. Whenever a cheaper metric $y_1$ has been measured at scale and an expensive metric $y_2$ has not, predicting $y_2$ from $(x, y_1)$ becomes a recurring bottleneck: it gates which compounds enter assays, which materials are synthesized, which protein variants are validated, and which environmental sites are monitored. Solving this regime well would let abundant cheap-metric measurements directly accelerate decisions that currently wait on expensive ones. Yet despite this pattern recurring across drug discovery, materials, biology, and environmental science, it has been treated as scattered ad-hoc tricks rather than a single problem. We introduce \textbf{Metric Shift} and a benchmark to fill that gap: 134 ordered metric pairs across six scientific fields, over 730K samples, a fixed evaluation protocol, and one-command reproduction. Our per-pair CSV release format is designed as a standardized submission interface, so future methods can be evaluated under identical pair filters and FDR protocol without rerunning the benchmark itself.

Our benchmark establishes a cautious baseline picture rather than a solution: plain concatenation of $y_1$ into the input is stable across MLP, XGBoost, and GPR, while five generic auxiliary-signal methods fail to reliably beat it benchmark-wide. For the single exception, Pretrain+Gated on \texttt{protein\_fitness\_expanded}, we propose a constructional criterion (shared-substrate Metric Shift, \S\ref{sec:results}), but two preregistered external tests did not confirm it. A reference baseline that propagates labels through the unlabeled $(x, y_1)$ pool (IRPL) closes part of the gap to oracle supervision but still leaves a macro-median $5.4\%$ relative $R^2$ shortfall (Table~\ref{tab:main}). This shortfall is a concrete target we leave to future methods.

\textbf{Limitations.} (1) \emph{Provenance:} all six datasets are re-curations of existing public sources. Our contribution is pair construction, validity filtering, protocol, and release, not raw collection. (2) \emph{Pair dependence:} within a dataset, metric pairs share entities $x$, so pair-level outcomes are not independent samples. We fit each ordered pair separately and aggregate by macro-median to avoid reweighting large pair inventories. (3) \emph{Field coverage:} the current release covers drug chemistry/pharmacology, protein biology, materials science, environmental monitoring, and climate science, but not yet high-energy physics, astronomy, or social science.

\textbf{Future work.} The gap to oracle supervision points toward methods that model $p(y_2 \mid x, y_1)$ explicitly and expose uncertainty under sparse $y_2$ supervision, rather than adapting generic SSL/MTL losses unchanged from vision settings. Promising directions include field-specific priors on the $y_1 \leftrightarrow y_2$ relationship, active acquisition of target-metric labels, richer representations beyond low-dimensional descriptors, and benchmarks with more than two metrics per entity.

\bibliographystyle{plainnat}
\bibliography{refs}

\appendix
\section{Dataset Curation Details}
\label{app:curation}

This appendix records the preprocessing choices behind the six benchmark datasets. In all cases the release artifact will point to the authoritative metadata file in \texttt{datasets/\{name\}/metadata.json}, and the benchmark only keeps pairs that pass the shared validity filter described in \S\ref{sec:problem}. The goal here is not to restate the main paper, but to expose the curation choices that would otherwise stay implicit when reproducing the benchmark.

\subsection{\texttt{zinc250k}}
\label{app:curation:zinc}

\texttt{datasets/zinc250k/features.csv} stores 14 RDKit descriptors per molecule, while \texttt{datasets/zinc250k/labels.csv} stores the three downstream properties \texttt{logP}, \texttt{QED}, and \texttt{SAS}. The benchmark is derived from the standard \texttt{250k\_rndm\_zinc\_drugs\_clean\_3.csv} split, and the provenance plus valid pair list are recorded in \texttt{datasets/zinc250k/metadata.json}. No pair is excluded by a closed-form formula in this dataset, so the benchmark filter reduces to the shared near-identity threshold $|\rho| < 0.95$.

\subsection{\texttt{air\_quality}}
\label{app:curation:air_quality}

\texttt{air\_quality} is a re-curation of the Beijing Multi-Site Air-Quality dataset with one shared feature table and one shared label table. We keep the standard meteorological covariates, convert wind direction into the continuous features \texttt{wd\_sin} and \texttt{wd\_cos}, and drop rows whose downstream pollutant labels are missing so that each retained pair is evaluated on a well-defined overlap. The resulting schema and pair list are documented in \texttt{datasets/air\_quality/metadata.json}.

\subsection{\texttt{jarvis\_materials}}
\label{app:curation:jarvis}

\texttt{jarvis\_materials} packages 14 low-dimensional composition and density descriptors in \texttt{features.csv} and six continuous materials targets in \texttt{labels.csv}. We keep the benchmark in the low-dimensional regime on purpose: the point is to isolate whether an always-available cheap metric helps, not to hide the effect behind a large encoder. The retained tasks, source provenance (JARVIS-DFT/NIST), and valid pair inventory are listed in \texttt{datasets/jarvis\_materials/metadata.json}.

\subsection{\texttt{protein\_fitness\_expanded}}
\label{app:curation:protein_fitness}

\texttt{protein\_fitness\_expanded} merges ProteinGym substitution assays into a single wide table while enforcing within-protein comparisons only. Features are mutation-level summary descriptors: \texttt{n\_mutations}, a protein identifier, and 20 amino-acid count differences. Labels are per-assay min-max normalized fitness measurements, with the normalization rule recorded in \texttt{datasets/protein\_fitness\_expanded/metadata.json}. Pair construction is intentionally conservative: we require within-protein pairs with at least 300 shared variants, and the metadata file also records the excluded cross-protein combinations so the benchmark does not silently compare incomparable assays.

\subsection{\texttt{drug\_admet}}
\label{app:curation:drug_admet}

\texttt{drug\_admet} is drawn from the Polaris Hub \texttt{biogen/adme-fang-v1} collection and then reduced to the largest complete four-label continuous subset. The preprocessing removes duplicate molecules by \texttt{canonical\_smiles}, records the upstream dataset and publication URLs, and explicitly notes that 10 molecules overlapping with \texttt{zinc250k} were removed to keep the benchmark datasets disjoint. These dataset-specific curation choices are stored in \texttt{datasets/drug\_admet/metadata.json}.

\subsection{\texttt{climate\_stations}}
\label{app:curation:climate}

\texttt{climate\_stations} is built from Open-Meteo historical retrievals over the ERA5-backed archive API for 2010--2022. Each row keeps only five lightweight context variables (\texttt{lat}, \texttt{lon}, \texttt{day\_sin}, \texttt{day\_cos}, \texttt{year\_norm}) plus five climate targets, and the resulting pair inventory is recorded in \texttt{datasets/climate\_stations/metadata.json}. We requested 12 cities but only 6 completed successfully. The dropped cities were \texttt{sydney}, \texttt{mumbai}, \texttt{los\_angeles}, \texttt{moscow}, \texttt{singapore}, and \texttt{cape\_town}, each failing after repeated HTTP 429 responses during data collection. The retained six-city benchmark therefore favors reproducible API-backed retrieval over manual patching.

\section{Implementation Details}
\label{app:implementation}

This section collects the details that matter for reproducing the benchmark mechanics but would be too bulky for the 9-page main paper. The benchmark paper is about protocol and evaluation rather than architecture novelty, so the implementation is intentionally simple and low-compute. All neural runs fit on a single commodity GPU, while the classical regressors in Appendix~\ref{app:classical} are CPU-feasible on the smaller datasets and remain modest on the larger ones.

\subsection{MLP training}
\label{app:mlp_training}

The default neural regressor used in the concat and auxiliary method experiments is a 3-layer MLP with hidden width 256 and Adam at learning rate $10^{-3}$. We use batch size 256, monitor validation $R^2$, and apply early stopping with patience 10. This is the same lightweight recipe across all datasets so that the benchmark signal is driven by the Metric Shift protocol rather than per-dataset architecture tuning. For the benchmark tables in the main paper, data splits are deterministic with \texttt{split\_seed=42}, the split ratio is 60/20/20, and the labeled subset is carved only from the training portion.

\subsection{Auxiliary-signal method hyperparameter grids}
\label{app:sensitivity}

The sensitivity sweep in this appendix tests whether the negative result against auxiliary-signal methods is merely a bad hyperparameter choice. We therefore tune on four held-out pairs: \texttt{QED}$\rightarrow$\texttt{SAS} and \texttt{QED}$\rightarrow$\texttt{logP} from \texttt{zinc250k}, plus \texttt{LOG\_HLM\_CLint}$\rightarrow$\texttt{LOG\_MDR1-MDCK\_ER} and \texttt{LOG\_HLM\_CLint}$\rightarrow$\texttt{LOG\_RLM\_CLint} from \texttt{drug\_admet}. Table~\ref{tab:sensitivity} is built directly from \texttt{results/sensitivity/\_sensitivity\_method\_level.csv}. Every method fails to beat concat on every held-out pair, and the best observed margin is still negative.

\begin{table}[H]
\centering
\small
\caption{Auxiliary-signal hyperparameter sensitivity on four held-out pairs. ``Max(best-concat)'' reports the largest per-pair $R^2$ margin achieved by any configuration, computed from \texttt{results/sensitivity/\_sensitivity\_method\_level.csv} and \texttt{results/sensitivity/\_sensitivity\_summary.csv}.}
\label{tab:sensitivity}
\resizebox{\textwidth}{!}{%
\begin{tabular}{l l r r r r}
\toprule
Method & Grid axes & Configs & Pairs & Any beat concat? & Max(best-concat) \\
\midrule
\texttt{consistency} & $\lambda_{\mathrm{cons}} \in \{0.1,0.5,1.0\}$; noise $\sigma \in \{0.05,0.1\}$ & 6 & 4 & 0 & -0.0184 \\
\texttt{pretrain\_gated} & lr $\in \{10^{-4},5\times10^{-4},10^{-3}\}$; epochs $\in \{30,60\}$ & 6 & 4 & 0 & -0.0181 \\
\texttt{graph\_oracle} & $k \in \{5,10,15\}$; $\lambda_{\mathrm{pseudo}} \in \{0.1,0.5,1.0\}$ & 9 & 4 & 0 & -0.0184 \\
\texttt{mtl} & $\lambda_{\mathrm{src}} \in \{0.1,0.3,1.0,3.0\}$; depth $\in \{2,3\}$ & 8 & 4 & 0 & -0.0184 \\
\bottomrule
\end{tabular}}
\end{table}

The pair-level file \texttt{results/sensitivity/\_sensitivity\_summary.csv} shows the same pattern from a different angle: the best configuration is negative on all four held-out pairs for all four methods. This matters because the failure is not just ``no single default wins overall''. It is stronger than that, namely that the tuned best case still fails to beat the simple concat baseline on any of the held-out benchmark pairs.

\subsection{IRPL}
\label{app:irpl}

IRPL is reported as a tractability probe assembled from known components, not as a claimed methodological novelty. The recipe uses three curriculum rounds that gradually expand the pseudo-labeled pool from 20\% to 35\% to 50\%, confidence ranking based on bootstrap variance, and a residual-calibration MLP that learns the correction on top of the current predictor. This design intentionally matches the benchmark's asymmetry: instead of forcing a generic auxiliary loss on $y_1$, it treats concat as the baseline and asks whether the remaining residual for $y_2$ can be improved with conservative pseudo-label expansion. Figure~\ref{alg:irpl_reference} gives the exact recipe.

\begin{figure}[H]
\centering
\fbox{%
\begin{minipage}{0.94\linewidth}
\small
\textbf{IRPL reference baseline used for reproducibility.}
This is an implementation recipe for the reference baseline, not a claimed methodological contribution.
\begin{enumerate}
\item Form concat features $z=[x,y_1]$ for labeled train $L$, unlabeled train $U$, and validation data.
\item Train a supervised MLP $h_0:z\mapsto y_2$ on $L$. Keep the model selected by validation $R^2$.
\item Fit a small residual MLP $r_0:z\mapsto y_2-h_0(z)$ on $L$ and use $h_0+r_0$ only if it improves validation $R^2$.
\item For each curriculum fraction $c\in\{20\%,35\%,50\%\}$, train a bootstrap ensemble on the current pseudo-labeled training set and score every $u\in U$ by prediction variance.
\item Pseudo-label all $U$ with the current inference model, then retain the lowest-variance $c$ fraction as candidate pseudo-labels.
\item Retrain a supervised MLP on $L$ plus the retained pseudo-labeled subset, then repeat the residual-calibration step on $L$.
\item Across the initial concat model and all curriculum rounds, return the inference model with the best validation $R^2$.
\end{enumerate}
\end{minipage}}
\caption{Implementation recipe for IRPL. Validation is used only for model selection. Held-out test data are never used during pseudo-labeling or residual calibration.}
\label{alg:irpl_reference}
\end{figure}

\subsection{Vanilla pseudo-label labeled-ratio ablation}
\label{app:vanilla_pl_ratio}

Table~\ref{tab:vanilla_pl_ratio} is the vanilla pseudo-label counterpart to Figure~\ref{fig:ratio} in the main text. Protocol is identical: same 134 pairs, same 5 seeds, same 60/20/20 split at \texttt{split\_seed=42}, same paired $t$-test per pair, same BH-FDR $q < 0.05$ pooled within each ratio's 134-pair comparison.

\begin{table}[H]
\centering
\caption{Vanilla pseudo-label improvement over concat baseline across labeled ratios (1\%, 5\%, 20\%, 5 seeds). Sig columns report raw $p < 0.05$ wins per dataset; the pooled BH-FDR ($q < 0.05$) counterparts referenced in \S\ref{sec:results} are 42/134, 5/134, and 0/134 at $r_L = 20\%, 5\%, 1\%$ respectively.}
\label{tab:vanilla_pl_ratio}
\resizebox{\textwidth}{!}{%
\begin{tabular}{lrrrrrr}
\toprule
Dataset & $\Delta R^2$ @1\% & $\Delta R^2$ @5\% & $\Delta R^2$ @20\% & Sig @1\% & Sig @5\% & Sig @20\% \\
\midrule
\texttt{air\_quality} & $-0.001$ & $+0.003$ & $+0.004$ & 0/28 & 18/28 & 22/28 \\
\texttt{climate\_stations} & $-0.000$ & $+0.001$ & $+0.001$ & 5/20 & 3/20 & 2/20 \\
\texttt{drug\_admet} & $+0.041$ & $+0.007$ & $+0.005$ & 2/12 & 2/12 & 0/12 \\
\texttt{jarvis\_materials} & $+0.007$ & $+0.011$ & $+0.015$ & 4/30 & 13/30 & 25/30 \\
\texttt{protein\_fitness\_expanded} & $+0.009$ & $+0.009$ & $+0.007$ & 2/38 & 6/38 & 7/38 \\
\texttt{zinc250k} & $+0.000$ & $+0.004$ & $+0.007$ & 0/6 & 2/6 & 6/6 \\
\textbf{Macro-median} & \textbf{$+0.003$} & \textbf{$+0.005$} & \textbf{$+0.006$} & \textbf{0.09} & \textbf{0.25} & \textbf{0.49} \\
\bottomrule
\end{tabular}%
}
\end{table}

Two observations contrast cleanly with IRPL (Figure~\ref{fig:ratio}). First, vanilla pseudo-label's macro-median $\Delta R^2$ is roughly flat and small as $r_L$ shrinks ($+0.006 \to +0.005 \to +0.003$ at $20\% \to 5\% \to 1\%$), whereas IRPL's grows in the opposite direction ($+0.007 \to +0.018 \to +0.026$). Vanilla PL does not exhibit the ``gains concentrate where concat is weakest'' pattern that defines IRPL's behaviour at low $r_L$. Second, the pooled BH-FDR significant-win count for vanilla PL collapses from 42/134 at $r_L = 20\%$ to 5/134 at $r_L = 5\%$ and 0/134 at $r_L = 1\%$, compared to IRPL's 71/134, 98/134, 90/134 at $r_L \in \{20\%, 5\%, 1\%\}$ under the same protocol, so the gap widens rather than narrows as labeled data becomes scarce. Both the curriculum pseudo-label expansion and the residual-calibration head in IRPL appear to be doing work the vanilla version does not.

\section{Split-seed Sensitivity}
\label{app:split_sensitivity}

The main paper fixes \texttt{split\_seed=42} for the benchmark, which leaves open whether the concat advantage is an artifact of that one split. We therefore reran three datasets chosen to cover different sizes: \texttt{drug\_admet}, \texttt{jarvis\_materials}, and \texttt{zinc250k}. We used split seeds $\{0, 7, 42, 100\}$ and kept the rest of the protocol unchanged. Table~\ref{tab:split_sensitivity} summarizes these reruns. The sign of concat's gain is preserved in all 12 runs, and BH-FDR win counts stay at $\geq 6/12$, $\geq 15/30$, and $6/6$ on \texttt{drug\_admet}, \texttt{jarvis\_materials}, and \texttt{zinc250k} respectively.

\begin{table}[H]
\centering
\small
\caption{Split seed sensitivity for concat at labeled ratio 20\%. Median $\Delta R^2$ is concat minus target-only.}
\label{tab:split_sensitivity}
\begin{tabular}{l r r r l}
\toprule
Dataset & Split seed & Pairs & Median $\Delta R^2$ & BH-FDR wins \\
\midrule
\texttt{drug\_admet} & 42 & 12 & 0.0460 & 6/12 \\
\texttt{drug\_admet} & 0 & 12 & 0.0259 & 7/12 \\
\texttt{drug\_admet} & 7 & 12 & 0.0207 & 6/12 \\
\texttt{drug\_admet} & 100 & 12 & 0.0430 & 10/12 \\
\texttt{jarvis\_materials} & 42 & 30 & 0.0190 & 19/30 \\
\texttt{jarvis\_materials} & 0 & 30 & 0.0264 & 21/30 \\
\texttt{jarvis\_materials} & 7 & 30 & 0.0205 & 15/30 \\
\texttt{jarvis\_materials} & 100 & 30 & 0.0234 & 17/30 \\
\texttt{zinc250k} & 42 & 6 & 0.0369 & 6/6 \\
\texttt{zinc250k} & 0 & 6 & 0.0386 & 6/6 \\
\texttt{zinc250k} & 7 & 6 & 0.0393 & 6/6 \\
\texttt{zinc250k} & 100 & 6 & 0.0389 & 6/6 \\
\bottomrule
\end{tabular}
\end{table}

The per-pair CSVs in \texttt{results/split\_sensitivity/} contain the underlying rows for each seed. We do not claim complete split invariance for every numerical value, but the benchmark-level conclusion holds: concat still beats target-only, the per-dataset ordering is preserved, and the strongest datasets remain strongest across alternate seeds.

\section{Classical Low-dimensional Regressors}
\label{app:classical}

Appendix~\ref{app:classical} checks whether the benchmark finding is an artifact of using an MLP backbone. We therefore reran the concat comparison with XGBoost, Gaussian process regression, and FT-Transformer~\citep{gorishniy_2021_ftt} on the same low-dimensional features. The ratio-20 CSVs are named \texttt{phase2\_\{dataset\}\_ratio020.csv} under \path{results/xgboost/}, \path{results/gpr/}, and \path{results/ft_transformer/}. The qualitative conclusion holds under each of the three model swaps: on all six datasets, concatenating $y_1$ still beats target-only, with BH-FDR significant wins on $\geq 104$ of the $134$ pairs for every regressor.

\subsection{Per-dataset summary}
\label{app:classical:per_dataset}

Table~\ref{tab:classical_regressors} summarizes the per-dataset gains under each model family.

\begin{table}[H]
\centering
\small
\caption{Concat gains under classical regressors and a tabular transformer at labeled ratio 20\%. $\Delta R^2$ = per-dataset median of concat $-$ target-only. FDR wins are pooled over all 134 pairs per regressor, with significant losses in parentheses.}
\label{tab:classical_regressors}
\resizebox{\textwidth}{!}{%
\begin{tabular}{l r r r r r r r}
\toprule
Dataset & Pairs & XGB $\Delta R^2$ & XGB FDR & GPR $\Delta R^2$ & GPR FDR & FT-Tr.\ $\Delta R^2$ & FT-Tr.\ FDR \\
\midrule
\texttt{zinc250k} & 6 & 0.0304 & 6/6 & 0.0338 & 6/6 & 0.0467 & 5/6 \\
\texttt{drug\_admet} & 12 & 0.0289 & 9/12 (3) & 0.0507 & 10/12 (2) & 0.0204 & 3/12 \\
\texttt{climate\_stations} & 20 & 0.0177 & 17/20 (3) & 0.0188 & 19/20 (1) & 0.0197 & 18/20 \\
\texttt{air\_quality} & 28 & 0.1873 & 28/28 & 0.1747 & 28/28 & 0.1922 & 28/28 \\
\texttt{jarvis\_materials} & 30 & 0.0109 & 24/30 (6) & 0.0122 & 20/30 (10) & 0.0191 & 15/30 \\
\texttt{protein\_fitness\_expanded} & 38 & 0.3291 & 37/38 (1) & 0.1175 & 33/38 (5) & 0.3545 & 35/38 \\
\midrule
\textbf{Total} & \textbf{134} & --- & \textbf{121/134 (13)} & --- & \textbf{116/134 (18)} & --- & \textbf{104/134} \\
\bottomrule
\end{tabular}}
\end{table}

The table is intentionally compact because the main paper already establishes the benchmark-level direction. The stronger point is not the exact median on any one dataset, but that a tree ensemble (XGBoost), a kernel regressor (GPR), and a tabular transformer (FT-Transformer) all preserve the same sign pattern on all 134 pairs in aggregate, with 121, 116, and 104 BH-FDR significant wins against 13, 18, and 0 significant losses respectively. All three regressors use 5 seeds. XGBoost is deterministic in this configuration, so its five replicates coincide and its paired tests reflect sign only. For pair-level confirmation, each per-dataset CSV contains the full directional-pair rows, including the 6-row file \texttt{results/gpr/phase2\_zinc250k\_ratio020.csv}.

\section{Per-pair Analysis}
\label{app:pair_analysis}

\begin{figure}[H]
\centering
\begin{subfigure}{0.48\textwidth}
\centering
\includegraphics[width=\linewidth]{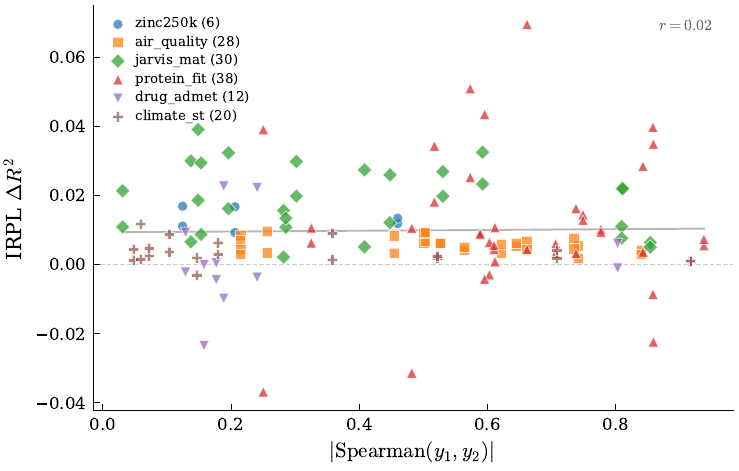}
\caption{vs.\ $|\mathrm{Spearman}(y_1,y_2)|$}
\label{fig:pair_spearman}
\end{subfigure}\hfill
\begin{subfigure}{0.48\textwidth}
\centering
\includegraphics[width=\linewidth]{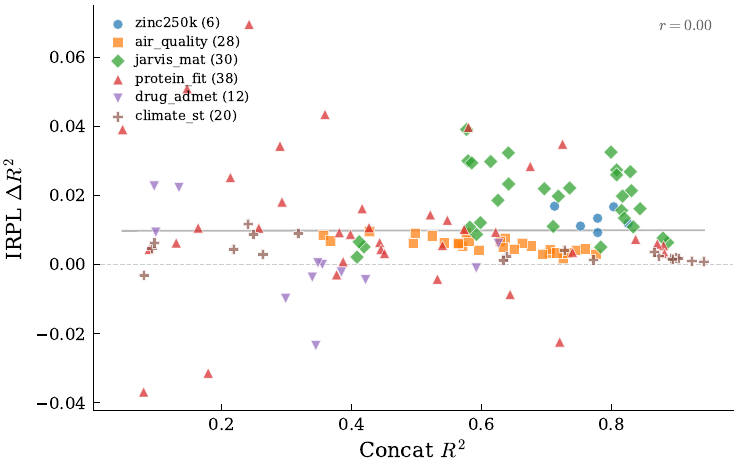}
\caption{vs.\ concat $R^2$}
\label{fig:pair_concat}
\end{subfigure}
\caption{Per-pair IRPL gain over concat baseline, across all 134 pairs colored by dataset. Neither marginal correlation (a) nor concat $R^2$ (b) predicts IRPL gains (Pearson $\approx 0$).}
\label{fig:pair_analysis}
\end{figure}

The main text reports that IRPL gains concentrate on weaker-concat datasets (Figure~\ref{fig:ratio}), but at the per-pair level across all 134 pairs, neither $|\mathrm{Spearman}(y_1,y_2)|$ nor baseline concat $R^2$ reliably predicts IRPL improvement (Pearson $\approx 0$ for both). The dataset-level concentration pattern does not reduce to a simple pair-level linear predictor, suggesting that the relevant structure operates at the dataset or field level rather than at the individual-pair level. Figure~\ref{fig:pair_analysis} visualizes this null result. Figure~\ref{fig:pair_spearman} tests marginal metric correlation, and Figure~\ref{fig:pair_concat} tests concat $R^2$.

The dataset-level pattern therefore does not manifest as a pair-level linear trend.

\section{Feature Dimensionality Headroom}
\label{app:headroom}

The low-dimensional features used in the benchmark raise a natural question: how much of the remaining gap is simply representational headroom? We probe this across two fields by swapping in pretrained-encoder embeddings on \texttt{zinc250k} (14-d RDKit descriptors $\to$ 384-d ChemBERTa~\citep{chithrananda_2020_chemberta} embeddings, 6 pairs) and \texttt{jarvis\_materials} (14-d compositional-statistics descriptors $\to$ 1000-d Mat2Vec~\citep{tshitoyan_2019_matscholar} element embeddings aggregated per composition, 30 pairs), keeping the same split protocol and $r_L = 20\%$. Table~\ref{tab:headroom} reports this feature-space swap.

\begin{table}[H]
\centering
\small
\caption{Feature-dimensionality headroom on \texttt{zinc250k} (6 pairs) and \texttt{jarvis\_materials} (30 pairs) at $r_L = 20\%$, 5 seeds. Medians computed across all directional pairs. Sig.\ pairs are BH-FDR significant at $q = 0.05$ pooled within each block.}
\label{tab:headroom}
\resizebox{\textwidth}{!}{%
\begin{tabular}{l l c c c c c}
\toprule
Dataset & Feature space & Dim. & Median target-only $R^2$ & Median concat $R^2$ & Median $\Delta R^2$ & Sig.\ pairs \\
\midrule
\multirow{2}{*}{\texttt{zinc250k}} & RDKit descriptors & 14 & 0.744 & 0.779 & +0.037 & 6/6 \\
 & ChemBERTa embedding & 384 & 0.822 & 0.856 & +0.019 & 6/6 \\
\midrule
\multirow{2}{*}{\texttt{jarvis\_materials}} & Compositional-statistics descriptors & 14 & 0.592 & 0.714 & +0.018 & 11/30 \\
 & Mat2Vec composition embedding & 1000 & 0.662 & 0.752 & +0.011 & 12/30 \\
\bottomrule
\end{tabular}%
}
\end{table}

The result tells the same story on both datasets. First, moving to a richer feature space raises the target-only ceiling modestly but steadily: $R^2 = 0.744 \to 0.822$ on \texttt{zinc250k} and $0.592 \to 0.662$ on \texttt{jarvis\_materials}, confirming that some fraction of the remaining benchmark gap is representational headroom rather than an inherent difficulty of the Metric Shift problem. Crucially, the jump is an \emph{improvement}, not a rescue of a broken baseline, since both low-dim features are far above chance to begin with. Second, concatenating $y_1$ still helps under the richer feature space on both datasets, and BH-FDR significance counts are preserved (6/6 $\to$ 6/6 on \texttt{zinc250k}, 11/30 $\to$ 12/30 on \texttt{jarvis\_materials}) even as the marginal $\Delta R^2$ shrinks (from $+0.037$ to $+0.019$, and $+0.018$ to $+0.011$, respectively). We read this as a structural statement about Metric Shift: $y_1$ carries conditional information about $y_2$ that a much richer encoder only \emph{partially} absorbs into its representation of $x$, leaving a residual that still produces BH-FDR significant concat gains. The low-dimensional regime our benchmark uses is the high-contrast corner of a continuum along which the $y_1$-helps effect attenuates but does not vanish. The irreducible residual is precisely the signal a Metric Shift method is meant to exploit.

\section{Extended Related Work}
\label{app:vision_ssl}

The short paragraph in \S\ref{sec:related} compresses a larger methodological point. FixMatch~\citep{sohn_2020_fixmatch}, FlexMatch~\citep{zhang_2021_flexmatch}, FreeMatch~\citep{wang_2023_freematch}, and Mean Teacher~\citep{tarvainen_2017_meanteacher} all share the same core recipe: perturb an input, demand consistency between teacher and student predictions, convert confident teacher outputs into pseudo-labels, and rely on the unlabeled data density to regularize the decision boundary. That recipe is very effective in image classification because labels are discrete, augmentations such as crops and color jitter are often approximately label preserving, and the cluster assumption makes entropy minimization behave like a useful prior rather than a random constraint.

Metric Shift breaks all three assumptions. First, our targets are continuous scientific measurements, so there is no natural one-hot pseudo-label target and no class-balance heuristic to exploit. Second, the inputs are 5--22 dimensional scientific descriptors rather than images. Gaussian noise on such descriptors is not the analogue of a semantic-preserving crop, and even mild perturbations can move a point off the physically meaningful manifold. Third, the problem is not ``unlabeled examples reveal the same label function more clearly,'' but ``the expensive target differs from the cheap metric even when both are measured on the same entity,'' so forcing prediction consistency under generic perturbations is often orthogonal to the conditional structure that matters.

This is why the appendix and the main paper both frame the negative result carefully. We are not claiming that SSL is ineffective in general, nor that vision-style methods never transfer outside vision. We are claiming something narrower and more benchmark-relevant: the shared inductive bias behind these methods is poorly matched to low-dimensional scientific descriptor regression where $y_1$ is always observed at test time, the target is continuous, and the useful structure lies in modeling $p(y_2 \mid x, y_1)$ rather than in discovering a label-invariant partition of $x$.

\section{Licenses and Attribution}
\label{app:licenses}

This section records the asset-level licensing information that supports the release plan described in the main paper. The benchmark will be released with Croissant metadata, dataset-level provenance, and a Zenodo DOI, but release must still respect the upstream terms under which the six constituent sources were obtained. Table~\ref{tab:license_summary} is the short view. The dataset-specific notes in Section~\ref{app:licenses:per_dataset} are the operational view.

\subsection{Summary table}
\label{app:licenses:summary}

\begin{table}[H]
\centering
\small
\caption{License summary for the six benchmark datasets.}
\label{tab:license_summary}
\resizebox{\textwidth}{!}{%
\begin{tabular}{l l l}
\toprule
Dataset & Upstream source & License / terms \\
\midrule
\texttt{zinc250k} & ZINC subset / Chemical VAE split & Academic-use redistribution with attribution \\
\texttt{air\_quality} & Beijing Multi-Site Air-Quality (UCI) & CC-BY-4.0 \\
\texttt{jarvis\_materials} & JARVIS-DFT (NIST) & Public domain / U.S. government work \\
\texttt{protein\_fitness\_expanded} & ProteinGym substitution benchmark & MIT \\
\texttt{drug\_admet} & Polaris Hub \texttt{biogen/adme-fang-v1} & CC-BY-4.0 \\
\texttt{climate\_stations} & Open-Meteo archive backed by ERA5 & CC-BY-4.0 with dual attribution \\
\bottomrule
\end{tabular}}
\end{table}

\subsection{Per-dataset notes}
\label{app:licenses:per_dataset}

\subsubsection{\texttt{zinc250k}: academic-use redistribution with attribution}
\label{app:licenses:zinc}

The benchmark uses the standard ZINC subset distributed through the Chemical VAE preprocessing path and retains attribution to the original ZINC resource. Our release will distribute the derived benchmark tables, metadata, and split definitions, while continuing to cite the academic-use condition named in the main paper. Users who need the upstream raw molecules remain responsible for complying with the original ZINC terms in addition to the benchmark packaging.

\subsubsection{\texttt{air\_quality}: CC-BY-4.0}
\label{app:licenses:air_quality}

The Beijing Multi-Site Air-Quality dataset is treated here as a CC-BY-4.0 asset. The benchmark release will therefore preserve attribution to the original dataset creators and to the UCI-hosted distribution used for curation. Our preprocessing only standardizes the shared feature/label schema and does not alter the underlying ownership.

\subsubsection{\texttt{jarvis\_materials}: public domain / NIST}
\label{app:licenses:jarvis}

JARVIS-DFT is a NIST resource, so the benchmark treats it as public-domain U.S. government work with attribution preserved to JARVIS/NIST. The benchmark release will package only the derived low-dimensional table and metadata needed for the Metric Shift protocol. This keeps provenance explicit while avoiding ambiguity about ownership of the upstream materials data.

\subsubsection{\texttt{protein\_fitness\_expanded}: MIT}
\label{app:licenses:protein_fitness}

\texttt{protein\_fitness\_expanded} is derived from the ProteinGym substitution benchmark, which is released under the MIT license. The benchmark release will retain ProteinGym attribution, preserve assay-level provenance in the metadata, and clearly mark that this dataset is a re-curated benchmark view rather than a new biological measurement campaign. Because the appendix lists the exact selected assays, downstream users can map each released column back to its upstream assay record.

\subsubsection{\texttt{drug\_admet}: CC-BY-4.0}
\label{app:licenses:drug_admet}

The \texttt{drug\_admet} subset is derived from Polaris Hub \texttt{biogen/adme-fang-v1} and is treated as CC-BY-4.0 in the benchmark release plan. Our release will therefore carry forward the original attribution, keep the source and publication URLs in the metadata, and note the dataset-specific filtering steps such as deduplication and removal of overlap with \texttt{zinc250k}. The benchmark adds protocol structure, not a change of ownership.

\subsubsection{\texttt{climate\_stations}: Open-Meteo / ERA5, CC-BY-4.0}
\label{app:licenses:climate}

\texttt{climate\_stations} combines Open-Meteo API access with ERA5-derived reanalysis values, so the benchmark keeps dual attribution to Open-Meteo and Copernicus Climate Change Service / ERA5. The benchmark release follows the CC-BY-4.0 attribution requirement and will preserve both upstream references in the metadata package. Because the dataset is API-curated rather than hand-entered, the appendix also records the dropped-city list from the collection stage for provenance completeness.

\end{document}